# Retail robots: ethical and political inquiries

**AUTHORS**
Giulio Mecacci (0000-0002-9092-8923) (corresponding author, giulio.mecacci@donders.ru.nl)
*Donders Institute for Brain, Cognition and Behaviour – Radboud University, The Netherlands*
Madelaine Ley
*Independent*
Filippo Santoni de Sio (0000-0003-3940-9885)
*TU Eindhoven, The Netherlands*

**ABSTRACT –** In this paper we present an encompassing discussion on the emerging field of the ethics of retail robotics. We start by defining the field and argue that there is value in investigating it as a specific subfield of technology ethics. We then proceed by isolating a small number of encompassing societal values for which retail robotics bear considerable impact. Each of the following sections are then dedicated to one of these values, which we discuss with a relatively peculiar, twofold approach. For each value, a “narrower” and a “broader” perspective are provided. The “narrower” perspective engages with a systematic analysis of the ethical implications of the many different aspects of retail robotics, across the entire range of contexts that the field concerns, from production and storage facilities to shops. The “broader” perspective concerns political and cultural issues of power and economics, and considers retail robotics for its role in structuring and maintaining a certain worldview. We believe and defend the working hypothesis that both the “narrower” and the “broader” perspectives are crucial in different ways, and that stakeholders in the retail robotics field should engage with both.

**DATA ACCESS STATEMENT –** No new data were generated or analyzed during this study

**CONTRIBUTOR STATEMENT –** The three authors contributed equally to the conceptualization and investigation aspects.
Giulio Mecacci wrote the initial draft. The three authors contributed to editing, integrating and revising the text.
Filippo Santoni de Sio is the main responsible for the methodological approach (the twofold structure of narrower and broader perspectives).

**ACKNOWLEDGEMENTS –** We would like to thank the ICAI lab “AIRlab” (AI for retail) at TU Delft for providing us with both the resources and the transdisciplinary environment which fostered the ideas this paper contains. Thank you also to the participants to the multidisciplinary workshop “Ethics of Retail Robots” where some ideas of this paper were presented and discussed. We also thank the SIAC PI group at the Donders Centre for Cognition for their support in reading and criticizing early drafts of this paper. Lastly, we are grateful to Jochem Snijders at Radboud University for his assistance in the formatting and preparation of this manuscript.

## 1. INTRODUCTION

As retailers across Europe and the United States are increasingly investing in, developing, and/or using robotics, some have started depicting a future in which we shop alongside robots in stores and work alongside them in distribution centers. Demand for retail robots has increased during the COVID-19 crisis, as retailers have struggled with the disrupted supply chains and heightened requirements for hygienic environments (Davey, 2022). Some countries now also have a labor shortage for retail work. Companies using retail robots rely upon the oft-used narrative that a new technology will alleviate the burden of labor and ease the shopping experience for the customer. The companies’ visions depict smooth worker-robot cooperation, an efficient supply chain, and satisfied customers. The promise of optimization is often paired with the potential for more sustainable systems with less waste. Yet, some important ethical and political issues lie below the surface of such a rosy picture.

Retail robots, specifically those designed and utilized in grocery stores and distribution centers, do not garner as much media or academic attention as robots employed in care settings, factories, or military operations. Initially, it may seem that robots stocking shelves or taking inventory do not warrant immediate attention. However, this paper aims to show that retail robots demand active ethical consideration in two distinct ways. We will delve into the various ethical implications that arise in the field of retail robotics, adopting a ‘narrower’ and ‘broader’ perspective. As a preliminary note, we want the reader to keep in mind that these concepts are merely intended to enhance clarity and readability, and they do not necessarily imply any theoretical judgments on which perspective is superior or more fundamental. In our opinion, as we will further argue, both perspectives are essential for developing a comprehensive understanding of the ethics of retail robotics.

What we define as the ‘narrower’ perspective focuses on identifying and categorizing the numerous ethical, legal, and societal implications of artificial intelligence (AI) and human-robot interaction (HRI) in the context of retail robotics. Retail robotics is an industry uniquely positioned to occupy the spaces and contexts where daily life of people and workers unfolds. The integration of robots into these spaces will significantly increase HRI for employees, customers, and the general public. Retail robots’ daily presence in grocery stores and warehouses will likely play a crucial role in shaping people’s perceptions of robots as co-workers and (social) agents. Retail robotics stands out as a unique case that promises to bring robots and humans closer together in everyday life, making it a subject of critical attention for both the future of work and HRI in general.

Specific concerns affecting actors and stakeholders in the retail automation industry deserve to be addressed under the same umbrella to aid current and future professionals in the field in promptly identifying ethical questions applicable to them. One primary objective of this paper is to provide a systematic map of these questions. This approach could be beneficial in at least two ways. Firstly, it should offer robot and AI ethicists a common vocabulary and a conceptual framework to organize the debate surrounding this field. Secondly, it may help engineers and entrepreneurs become aware of the potential ethical implications when designing and deploying retail robots.

Similar attempts to map emerging fields have been successful in the past. For instance, Mittelstadt et al. (Mittelstadt et al., 2016) provided an early valuable conceptual scaffolding for future investigations into the ethics of algorithms. We will adopt a similar approach and develop a prescriptive framework structured to maximize usability for a broad multidisciplinary audience. The main issues discussed in the paper under this narrower perspective are those of job security, environmental sustainability, people’s psychological and physical well-being, and privacy and autonomy.

We argue that the narrower approach described above, which focuses on specific values involved in the design and development of retail robots, is insufficient for a truly comprehensive ethical analysis. Each of the values and issues presented can and should be considered part of a broader–and perhaps deeper–ethical and political discussion about the role of automation, the value of human work, the future of the planet, and the risks of datafication. We will briefly outline these broader ethical and political issues. While these issues have already received great attention in the academic and public debate, we believe it is crucial to demonstrate their connection to the development of retail robots. In essence, this paper serves as a call for individuals interested in various aspects of retail robots–designers, developers, managers, investors, users–to also consider a ‘broader’ perspective on these ethical and political problems in their reflections and choices. Retail robots are deeply intertwined with cultural issues of power, connection, and economics. In a sense, retail robotics embodies and contributes to the manifestation of a worldview characterized by relentless, dehumanising consumerism. We propose that this worldview may be worth radically challenging in favor of a more genuinely sustainable (in the broadest possible sense) approach to life on this planet. Unquestioningly embracing the narrative of efficiency and effectiveness that retail robotics at least partially entails, we argue, comes at a cost. For instance, it means relinquishing a certain type of connection with nature that are intrinsically valuable or abandoning certain daily interactions that we may or may not realize are essential components of a socially and psychologically healthy lifestyle. In synthesis, this second–and perhaps more ambitious–component of this paper is meant to invite the reader to radically rethink whether and to what extent pursuing (retail) automation at all costs wouldn’t eventually cost too much.

*Our working hypothesis is that both the narrower and broader perspectives are crucial in different ways, and that stakeholders in the retail robotics field should engage with both*. A too close look at technological progress and its immediate consequences may lose sight of the broader pictures. But political activism without engagement with technology risks losing grip on the reality of tech innovation. We call this a hypothesis because it is challenging to fully confirm or reject the validity of such claim, and a theoretical paper, we contend, is not the right medium anyways. This hypothesis can only be tested over time and by those who decide to adopt it in their practice. In fact, we maintain that the two perspectives may in different but equally important ways influence technology design and institutional decision-making at different scales, both in terms of time and governance. While the narrower perspective may provide immediate understanding of short-term implications for technology creators or retail companies, these actors may consider the broader perspective to gain control over, and anticipatory insight into, longer-term implications. Conversely, the broad perspective would enrich policy makers who need to act at a governance level and appreciate political considerations. However, the narrower perspective would inform these actors on the intermediate steps that could contribute to realizing or preventing different long-term societal narratives.

Our hypothesis is also relatively original and non-trivial because the two perspectives we propose are often kept separate, and their discussions are usually lead in different research and academic communities, hosted by different media outlets and consumed by different readers. For instance, in the field of philosophy of technology, a narrower approach is typically endorsed by more “analytic” or “applied” ethical approaches that look at the ethical implications of specific technologies, while the broad one is typically endorsed by more holistic approaches that look at the risks of technology or automation considered as a general social or cultural phenomenon (the so-called “humanities philosophy of technology” usually connected to the so-called continental approach to philosophy) (Franssen et al., 2024; Scharff & Dusek, 2014). Interestingly, representatives of the different approaches sometimes present the other approach not only as incomplete or insufficient but also as unsound or otherwise misleading. Typically, advocates of more analytic and applied approaches tend to present the other approach too broad and theoretical to be helpful in address concrete ethical design, development, or use questions (Franssen et al., 2024; Van den Hoven, 2013), while advocates of broader ethical and political approaches sometimes reject “applied approaches” for missing out on the important general philosophical question about technology, and dangerously diverting the attention to questions about specific technologies, thereby implicitly accepting an (optimistic and wrong) intellectual frame (Scharff & Dusek, 2014).

In the field of design studies, what we call a narrower approach is typically endorsed by Value-Sensitive Design (Davis & Nathan, 2015; Van den Hoven, 2013) and aims at rethinking as well as redesigning a specific product with a broader set of values and stakeholders in mind. A broader approach is taken by Critical, Speculative, Social, Adversarial Design (Auger, 2013; DiSalvo, 2012, 2022), which uses design practices as a means to prompt a broader reflection and debate about the future of society and the role (specific) technologies should play in it. As we said, in exposing the readers of this paper to both perspectives at once we suggest (“somewhat experimentally”?) that they may be pursued in tandem, rather than being considered as rival, mutually exclusive options. Whether one belongs to an intellectual tradition or audience that commonly operates at the level of broader ethical and political discussion or whether they are part of those who need to make technical or organizational strategic decisions, and whether one is able to address the ethics of automation only from a narrower or broader perspective, it is important to acknowledge that both approaches are valuable when inquiring into a specific technology. Or, at least, so we here tentatively argue in relation to retail robotics.

This paper discussion is structured using the concept of “values” as a lead. In the last decades much research has been dedicated to the ways human values (should) guide how a technology is designed, implemented and perceived ((Van den Hoven et al., 2015), p.1). A value is broadly understood as “what is important to people in their lives” ((Friedman & Hendry, 2019), p. 23), which depends “substantively on the interests and desires of human beings within the cultural milieu” ((Friedman et al., 2007), p.2). From literature review and direct exposure to a number of stakeholders in the field, we discerned the following values to be most relevant for the beginnings of ethics of retail robotics: job security, environmental sustainability, psychological and physical wellbeing, privacy and autonomy. In fact, the authors of this paper have been members of the ICAI lab “AIRlab” (AI for Retail) that was hosted by Delft University of Technology (The Netherlands) between 2019 and 2024. The LAB was dedicated to exploring robotic solutions that can be applied throughout the retail supply chain, from warehouses and stores to customers. As philosophers of technology, our specific research focus in the project was on the ethical implications of robotization in the retail industry, ranging from production to logistics and distribution.

In the following section 2, we set the ground by considering fundamental and definitory matters. We also provide a first encompassing rendition of the values and implications that will be discussed in the successive sections. In each of those sections, we will explore one theme from both the ‘narrower’ and the ‘broad’ perspective, respectively. In section 3, we discuss retail robotics from the angle of workplace and job security, as well as some broader considerations about the future of labor and technological innovation as a social and cultural phenomenon. In section 4, we talk about environmental sustainability, broadening up the topic with a brief discussion on the consumeristic attitudes that retail robotics may promote. In section 5, we talk about psychological aspects and well-being, and how they may be affected by the introduction of robots in retail, and we propose a brief discussion on the loss of human connection brought about by a faceless process of acquisition and consumption. Section 6 talks about privacy and autonomy in retail robotics, and it makes some broader suggestions on how society itself is set adrift by (retail) automation towards a path of data exploitation with deeper implications for human freedom and dignity.

## 2. Retail Robots, stakeholders and values

We use the term ‘retail robot’ to refer to an embodied and computer operated machine used for (partially) automated tasks along the retail supply chain. There are many variations of these robots, and we use this section to provide a sense of the robots currently in use and in development. There are three main contexts wherein these systems are used, namely: stores, warehouses or distribution centers, and delivery. Each of these contexts requires different functions and involves different interactions with humans, therefore inviting unique ethical considerations. The table below intends to provide clarity, although we understand that a fixed and tidy table is not wholly representative of the dynamic effects of retail.

The stakeholders directly affected by retail robotics are employees, customers, and business owners. As retail is a complex global system, however, the effects of retail robotics are felt far beyond three tidy human categories and consideration should be extended to: the environment (e.g. land under and around buildings and roads, air space, water usage, mineral extraction sites, waste sites), political and economic systems, and social and physical infrastructure.

A retail robot’s appearance, capabilities, and interaction with humans will depend on the context and purpose. With the current state of technology, robots are not able to generalize well over situations that are highly variable, especially when it comes to unpredictable environments populated by a variety of possible interactions. Objects in open and uncontrolled environments (like a shop) come in potentially infinite different shapes; they are located in a variety of sometimes unexpected places; they are differently and unpredictably illuminated; they may be affected by a number of accidental changes over their original form. Therefore, current robots tend to be designed to perform specific and more predictable tasks. A robot that cleans the floors, for example, will typically not also greet customers, stock shelves, and do heavy lifting.

Robots also range from industrial to social, and autonomous to collaborative. Heavy lifting robots in distribution centers, for example, are not designed to have human-like features or sensibilities. On the other end of the spectrum, there are greeting robots in stores that are explicitly designed for social interaction with humans. Some robots, like a floor cleaning robot, work alone at night, while others, like one transporting in the warehouses, work alongside human workers.

**Table 1: Types of retail robots and corresponding stakeholders**

| Context | Task | Stakeholders |
| --- | --- | --- |
| Store | - Cleaning (floors)<br>- Scanning inventory (via QR codes)<br>- Scanning aisles for obstacles<br>- Restocking (bringing items from storage and/or stocking shelves)<br>- Greeting customers | - Customers<br>- Store owners<br>- Employees (front-line, managers, contract)<br>- Competitors (e.g. adjacent companies, gig workers) |
| Warehouse/Distribution Center | - Heavy lifting (autonomous or collaborative with humans)<br>- Transport<br>- Cleaning (floors)<br>- Scanning inventory (via QR codes)<br>- Restocking (bringing items from storage and/or stocking shelves) | - Customers<br>- Store owners<br>- Employees (front-line, managers, contract)<br>- Competitors (e.g. adjacent companies, gig workers) |
| Delivery | - Semi-autonomous vehicles<br>- Drone delivery<br>- Sidewalk robot delivery | - Customers<br>- Store owners<br>- Employees (front-line, managers, contract)<br>- Competitors (e.g. adjacent companies, gig workers)<br>- Other drivers |

**Table 2: Values at stake in retail robotics with some possible concerns**

| Values | Brief description of possible concerns |
| --- | --- |
| Job security | - Job loss<br>- Job displacement<br>- Deskilling<br>- Reskilling |
| Environmental sustainability | - Increased energy consumption<br>- Increased usage of non-renewable materials and packaging<br>- Overconsumption/overproduction<br>- Decreased responsibility of consumers towards goods' sourcing |
| Psychological and physical well-being | - Increased social alienation of workers and consumers<br>- Increased risk of physical harm due to street and shop level automation |
| Privacy and autonomy | - Increased collection of personal data and biometrics via sensors<br>- Hawthorne, chilling and other behavioral alterations<br>- Profiling and microtargeting |

## 3. Designing worker-centered robots and democratizing the innovation process

### *3.1. Designing Worker-Centered Robots*

Robotization may bring about loss of jobs or job displacements in the retail sector. Automation of industrial production processes, specifically those introduced by recent digital technologies, AI and robotics, have been discussed at length in its pros and cons, and its consequences for the labor market have been covered in books and specialized literature. Readers may find in the contemporary classic report by Frey and Osborne (Frey & Osborne, 2017) an ideal starting point if they want to delve into the vast amount of literature produced in recent years that partially stemmed from that study (Lima et al., 2021). In the 2017 report, the authors predict that "computerization [will be] principally confined to low-skill and low-wage occupations", which makes it of high relevance in the context of retail industry, where these types of jobs are a significant amount. While this observation is applicable to manufacturing and industry and logistics across the board, retail's peculiarity lies in the fact that it may see the advent of a new generation of robotics systems in frontline and customer service (Meyer et al., 2020). This means frontline employees may need to undergo gradual reskilling to develop different competences, and their number may at some point drastically decrease. The current check-out kiosks give a glimpse into that possible future, and the retail company “Pick&Go” has already deployed one of the first completely unmanned shops in Singapore (*AI Unmanned Convenience Store in Singapore*, 2025)).

The degree and rate to which this phenomenon will take place depends on several factors, amongst which acceptance from both employees and customers (Meyer et al., 2020; Song & Kim, 2022; Xiao & Kumar, 2021), general innovation policies and regulations and the actual capacities of the automated systems. In fact, certain tasks, despite the fact that they might *prima-facie* be classified as low skill, and therefore in principle "highly automatable", require specific cognitive skills, a significant one being the capacity to reason and act upon common-sense knowledge. This becomes particularly relevant in real-world scenarios when computer vision and robotic manipulation are supposed to address a vast array of unpredictable and complex interactions with the environment, especially one populated by other intelligent agents, such as humans and animals.

Navigating and performing complex manipulations in a physical shop still represents a significant open challenge due to the unpredictability of the environment. When there are humans about, there is a degree of spontaneity and confusion that robots find hard to adapt to. A robot may, for example, be able to scan inventory when items are in the correct location. However, people often place items randomly throughout the store. People also move spontaneously, which is hard for a robot to adapt quickly and in small spaces (Cui & Trinkle, 2021). It is possible some of these challenges could be addressed in the near future due to the recent introduction and popularization of novel approaches to AI that could enable more sophisticated high-level planning, such as foundation models (Jones, 2023). Large language models (or LLMs, of which the popular application ChatGPT is one example) (Browning & LeCun, 2023), part of this broader family, have been recently increasingly shown to be applicable to a wide array of multimodal inputs and be suitable to govern robotics systems' actions (Driess & Florence, 2023). We might have to wait and see how and to what extent those theoretical advances can be translated into practical problem-solving capacities that are relevant to embodied systems like those operating in retail robotics. In the meantime, humans will remain in stores.

From the point of view of the workforce, the automation of the retail work raises societal issues similar to those emerging in other domains. Workers whose job may become redundant will need financial assistance and support in finding a new job, workers whose job will be changed by the introduction of robots will need new training to be able to safely and effectively interact with the new robot-collaborator. From an ethics of technology perspective, and in particular one that wants to take a “design stance”, pro-actively addressing potential ethical issues during technological development rather than just observing them when the technology is fully developed and introduced in society (Santoni de Sio, 2024; Van den Hoven, 2013), the challenge is that of systematically accounting for workers’ rights, needs, and values since the early stages of the design of the robots and their interactions with human workforce. These include the workers’ physical and mental well-being and other basic rights–e.g. privacy–, as well as their moral autonomy, and the opportunity to perform so-called ‘meaningful work ((Santoni de Sio, 2024), ch. 4, 6).

### *3.2. Democratizing the Innovation Process*

However, one may also take a more radical stance and wonder to what extent the workforce and other people’s views should be taken into account not only in relation to the question of *how* to design and introduce the robots but also in the choice of developing and introducing retail robots in the first place. In the field of design studies, various methodologies have been proposed to foster and realize this more radical and “frictional” participation of interested parties in the reflection and steering of the innovation and technological process. These go under the sometimes overlapping categories of critical and speculative design (e.g. (Pierce, 2021)). Specific application of these methodologies to the field of robotics have also been explored (Zaga, 2024). Another important intellectual and activist movement reclaiming the centrality of oppressed and marginalized groups in innovation is that of design justice (Costanza-Chock, 2020). The general philosophical idea behind these movement is that we should not succumb to a narrative about “the future of work” largely shaped by the visions and ambitions of technology developers and (big) companies and we should rather create spaces where alternative and conflicting visions and ambitions–especially those of workers or other marginalized people and communities–can be developed, and acquire visibility and political relevance in the choices about changing work spaces and practices.

## 4. PROMOTING SUSTAINABILITY AND RETHINKING CONSUMERISM

### *4.1. Promoting Sustainability*

Environmental sustainability in retail follows similar lines to the more general discussion on industry robotization, with some important peculiarities. Robots help optimize the supply chain by contributing to more accurate inventory, which can help suppliers adjust to purchasing patterns and ultimately decrease waste. There is also less inventory lost to human error. Streamlining retail work through the use of robotics, therefore, might be said to contribute to sustainability efforts of retail companies.

On the other hand, increasing the number of intelligent machines operating in production and delivery brings about an increase in the demand for both energy and non-renewable materials. Efforts to transition to renewable energy, as shown by e.g. the UN's Sustainable Development Goals Report (see Goal 7) (*THE 17 GOALS | Sustainable Development*, n.d.), are still insufficient to meet UN's sustainability targets, especially in least developed countries. It is not clear whether and to what extent the production efficiency that robotization could grant the retail industry (e.g. by making possible to keep working at night, in low lighting condition, or by simply eliminating the need for employees to physically travel) would be enough to compensate the energy costs of producing, maintaining, powering and cooling down the machines (Edouard et al., 2022). It is good to keep in mind that some advanced AI techniques, despite the absence of moving hardware or embodied components (e.g. large language models) are well known to require a disproportionate amount of energy and cooling water to work (George et al., 2023; Mytton, 2021; Van Wynsberghe, 2021). On the bright side, there are significant efforts in the robotics community to minimize energy consumption and the environmental impact of materials by investing in biologically inspired electronics (Hartmann et al., 2021).

Some environmentally relevant consequences may be directly related to retail robotization. Certain methodologies for robotic manipulation may make necessary for packaging to be arranged and tagged appropriately, and that certain suitable materials are used (Garcia Ricardez et al., 2020). Where this does not per se equal to an increase in packaging material, it is likely to result in the need to wrap or box certain goods with odd shapes and unsuitable textures, like fresh produce, that in traditional grocery shops would normally be shelved unwrapped in crates. Advances in soft robotics are currently bringing interesting results in addressing manipulation challenges for fresh produce (Mulholland et al., 2024), but more time is needed to see to what extent those solutions will be cost effective and widely implementable in practice.

## *4.2. Rethinking consumerism*

To the extent robotics could further facilitate buying behavior, e.g. by improving accessibility and dispatching times (Cohen, 2018), there is a couple of possible implications to consider. First, increasing effortlessness and a carefree attitude towards purchasing products may lead to overconsumption, on the consumer side, and overproduction, on the producer side. Despite not directly related to embodied automation and robotics, it is meaningful to look at the recent popularization of online shopping platforms that, thanks to extremely low costs of production and logistics, can engage in aggressive discounting policies (and borderline deceptive ones, see e.g. the obviously scripted, non-skippable, fortune wheel during bootup of many Chinese retail apps), thereby promoting increased consumeristic behavior. Temu, Shein, Aliexpress are cases in point.

Second, the progressive shift towards online shopping, something that robotization is meant to facilitate by e.g. improving logistics, may lead to a progressive detachment between consumers and the sourcing and nature of what is consumed. This may negatively affect their responsibility towards conscious consumption. In fact, consumers may gradually relinquish the opportunity offered by brick-and-mortar stores to feel responsible and personally inquire about a certain product’s qualities, and to see and compare with their own eyes different products in the shelves (where that applies). Missing out on the physicality of in-store shopping is one further step of disconnection with how we get our food and goods. While the effects of this may not easily be measurable, we contend that the lack of physicality may well have an impact on people’s sense of responsibility. In this sense, consumer protection law will need to take stock and adapt to the changing technological and societal landscape to keep transparency and accountability of retail companies in check. Even where physical stores will remain a desirable option, the increasing presence of robotic assistants, both embodied or virtual, may gradually decrease the chances of customers seeking for a friendly heads up on products’ origin and quality (Rancati & Maggioni, 2023).

The emergence of retail robots requires specific ethical research on the technical aspects of the technology, but, we argue, is also an invitation to question a deeply rooted ecological disconnect. Farmers, activists, indigenous communities, and scholars have been challenging dominant food systems for decades, claiming that the science and technology it produces shirks responsibility and care for human and non-human life (Carlisle, 2022; Chatzidakis et al., 2020; Shiva, 2016; Trevilla-Espinal & Peña-Azcona, 2020). Robots, of course, are not the cause of unsustainable consumerism. Nor will they be the solution to it. When looking at the motivations for developing retail robots, however, we can see that they emerge from a long history of using technology for convenience and profit within food systems. Grocery stores and distribution centers, with their wide aisles and smooth floors, are far from busy and spontaneous marketplaces. The ever-bright lights do not reveal the time of day nor does the produce aisle indicate locality or seasonality— strawberries are available all year round, as is the sliced pineapple in a plastic container. Meat need not be cut at home, but is ready to toss into the frying pan. These are some examples of how corporate grocers, the ones who are likely to use robotics, already create shopping experiences that are devoid of ecological connections. Before continuing down this path, we might pause to ask whether further automation in retail systems is desirable, especially considering the seismic shifts in the climate that are now upon us globally. Investments that are now allocated to retail robotics might be better used towards projects that better foster a sense of connection to the lives—human and more-than-human— that bring us our nourishment and goods.

# 5. PROMOTING SAFE AND MEANINGFUL INTERACTIONS AND RETHINKING CARE AND AUTOMATION

## *5.1. Promoting safe and meaningful interaction*

Robotization could affect the quality of life for sector workers and customers alike. The experience of social alienation in employees participating in partially automated workflows has been for long time well known and studied (see e.g. (Faunce et al., 1962)), so we do not see anything qualitatively new with the progressive robotization of the retail sector. It remains a significant concern that the progress in humanizing automated workplaces seems to be still lacking behind, with reports of cutting-edge logistics facilities (e.g. Amazon’s highly automated fulfillment centers) being dominated by efficiency ideals and automation-centric policies of Taylorian memory (Taylor, 1911), with employees having to time their toilet breaks on machines’ rhythms (Guendelsberger, 2019). Moreover, the massive introduction of data- and AI-driven (robotic) systems may create significant changes in the control and power relationships between managers and employees’, due to the comprehensive, instantaneous, interactive and opaque functioning of these systems (Kellogg et al., 2020).

In shops the presence of robotic assistants, both embodied and virtual, may introduce sensible changes in the customers’ experience, while potentially generating some ethically relevant concerns. As mentioned in the previous paragraph, losing human contact has important consequences for responsibly knowing and selecting the goods to purchase. It is furthermore important to consider that human emotional contact is considered in itself valuable (Makarius et al., 2020), e.g. to promote mental well-being and reciprocal care, and may be therefore sought by a significant number of customers, sometimes even constituting the reason to shop. There seems to be no consensus on how automation and robotics presence in shops is received by customers. On the one hand, some research seems to point towards customers having negative feelings about robotic assistants. For instance, some of these customers pointed out how Stop & Shop’s storefront robot, Marty, is “creepy”, wondering if it were even useful at all, with one customer remarking: “It’s really not doing much of anything besides getting in the way” (Gallucci, 2020).

On the other hand, research has shown that a robot's usefulness, social capability and appearance, together with the novelty effect its introduction brings about, are positive predictors of consumers' acceptance of retail service robots (Rancati & Maggioni, 2023; Song & Kim, 2022). Other scholars concluded that whether robotics technology is worth using over human employees may be highly dependent on the context, in the sense that it may "erode some of the positive effects of a pleasant encounter [with a human employee] and, at the same time, offset some of the negative effects of an unpleasant encounter" (Giebelhausen et al., 2014). All in all, determining right scenarios and better practices for deploying robotic assistants is not trivial (Xiao & Kumar, 2021), but if such introduction is ultimately deemed to be desirable or unavoidable, co-presence of robots and human assistants may constitute the best compromise, and a way to facilitate acceptance in transitioning towards highly automatized shopping environment (Van Doorn et al., 2016).

More in general, it is interesting to consider how the progressive adoption of robotics in the field of retail, and in particular in the shops, may partially contribute to gradually diminish the feeling of anxiety that characterizes human-robot interaction, especially in laypeople (Makarius et al., 2020; Song & Kim, 2022). As research indicated, repeatedly exposing individuals to a certain robotic agent may significantly contribute to reduce the feelings of uncanniness generated by appearance, motion, and intelligent behavior in general (Złotowski et al., 2015). At a societal level, the introduction of robotic agents in retail points may increase by orders of magnitude the sheer amount of exposure that a layperson would normally get. This may influence not only societal acceptance and attitude towards embodied agents, but to technology in general. Whereas this, per se, is neither positive nor negative, it is something to consider carefully when evaluating the wider societal impact of retail robotics, e.g. in the context of technology governance or policy making.

Despite a steady–and we think encouraging–growth in research activity on safety and ergonomics in industrial collaborative robotics (Gualtieri et al., 2021), robotization in retail, and specifically in shops and public places, could bring about some risks of physical harm that require to be considered for that specific context. In fact, safety measures are mainly designed and developed with both trained personnel and specifically designed infrastructures in mind. Interaction with laypeople in an open, partially unstructured environment, makes potential safety hazards for customers and employees alike harder to predict and prevent. The expectedly frequent compresence of robots and non-trained individuals in open environments with a high number of variables could significantly heighten the risks. This is further problematic as robotization of the retail sector is giving a significant (perhaps the most significant) push on street-level automated logistics, as entire fleets of fully autonomous drones are progressively crowding urban areas, coordinating their activity with vehicles and vulnerable road users alike, with reports of unaccounted accidents. Allegedly, and as a simple example, a food delivery robot in Helsinki recently crashed into a parked car, damaging it. After being recovered by a passerby, the robot proceeded to flee the scene (Yle News, 2024). In southeast China, a shopping mall robot fell off an escalator and knocked down two customers (BNONews, 2020).

## *5.2. Rethinking care and automation*

From a broader political perspective, as food and goods become increasingly streamlined and automated through the use of robotics we should also widen our view beyond care to consider how this affects people’s sense of connection and care amongst each other. Grocery stores or distribution centers may not be obvious sites to focus on community care, but their role in fostering a sense of belonging became evident during the COVID-19 lockdowns and restrictions (Mayfield, 2024; Parsons et al., 2024). Each year, however, has seen increased further automation in grocery shopping. The stores themselves, with the factory-like aisles and individual check-out stations, streamline the movements of purchasing and work, rather than fostering interaction. Within stores, for example, people move, dare we say, quite robotically by avoiding eye contact and rushing through the self-checkout kiosk. If not venturing out to the store, people click on screen with the expectation of fast delivery and constant availability. Robots are another step within this wider move towards automation.

We are not romanticizing grocery store interactions and suggesting that every trip to the shop will or should be socially meaningful. Nor are we suggesting that retail robots are the cause of some great disconnect. Instead, we are pointing out that these new technologies are *further* contributing to a wider movement of separation within our societies. As many Western countries have public health worries about rising rates of loneliness (Parsons et al., 2024; Turkle, 2011; Wilkinson, 2022), which became more concerning during and after COVID-19 lockdowns, we again argue for a broader look when considering implementing retail robots at scale. If this technology becomes prevalent, there will certainly be less opportunities between people (workers and customers alike) to connect with one another—even if it is just to ask where the milk is.

## 6. Protecting privacy and challenging the data society

### *6.1. Protecting privacy*

For longer than a century, privacy has been discussed as a fundamental "right to be let alone" (Warren & Brandeis, 1890). On the one hand, privacy is therefore inherently desirable. On the other hand, the infringement of such fundamental right is known to bring about further undesirable consequences on authenticity, i.e. the possibility for individuals to remain "true to themselves" and, ultimately, free to conduce their life the way they want and make their own decisions. The effect of being watched on one's conduct were famously hypothesized by Jeremy Bentham in the 18th century with his idea of "panopticon", and they materialized in connection to the early 20th century western industrialization process with studies such as the Hawthorne Plant experiments (Roethlisberger & Dickson, 2003). More recently, the role of digitization and robotization in creating an effective surveillance system, was increasingly acknowledged (see e.g. Shoshana Zuboff's *The Age of Surveillance Capitalism: The Fight for a Human Future at the New Frontier of Power* (Zuboff, 2019)), and specific concerns about the retail sector emerged, e.g. in relation to the retail giant Wal-Mart (Haiven & Stoneman, 2009). The retail giant, known for its capillary control structure, has for instance used radio frequency identifier tags (RFID) to learn and detect behavioral patterns of buyers and employees alike. Goods that are more prone to be stolen (e.g. due to their higher value) would be used to prompt focused CC camera surveillance activity towards certain customers. Similarly, RFID tags could be used to check on employee’s efficiency and machine learn all sorts of behavioral patterns.

Robotization of the retail sector may create a significant quantitative difference in the ability to monitor customers, collecting and potentially clouding a vast amount of information. We draw attention towards three concerns in particular, all related to privacy infringement and its consequences.

*First*, robots deployed in public retail environments may need to process information on customers' behavior and their environment. In several cases the information that needs to be collected for the proper navigation and functioning of some robots is sensitive and raises both privacy and cybersecurity concerns. Just as a mere example, a very simple vacuum cleaning iRobot Roomba collected intimate pictures of its owner which ended up on Facebook (Guo, 2022). Designing embodied systems that absolve their function without extracting sensitive information is a challenge and a concern, granted it is even possible to do so without relying on passive cybersecurity, i.e. trying to prevent malicious access to data *after* it has been clouded and or stored. The capacity to successfully navigate, and increasingly to manipulate objects in an environment shared by humans, will require the ability to predict their behavior. This, in turn, may require recognizing and computing bystanders’ intentions, which is the object of recent regulations like the General Data Protection Regulation of the EU ((European Parliament, 2016), Article 4(14)), and the AI Act ((Regulation (EU) 2024/1689 of the European Parliament and of the Council of 13 (Artificial Intelligence Act), 2024) Title 2, Chapter 5), the latter of which is prohibiting "the use of the ‘real-time’ remote biometric identification system in publicly accessible spaces", with some notable exceptions for law-enforcement.

*Second*, and connected to the above data collection risks, robots deployed in public spaces in the context of retail may have a chilling effect on customer's behavior. A chilling effect is when an individual or group refrains from freely engaging in (controversial) discussions for fear of infringing upon some moral or legal norm, thereby limiting their freedom of expression (Murray et al., 2023). A similar behavioral effect is called Hawthorne effect, which consists of individuals modifying aspects of their behavior in response to the feeling of being observed or studied (McCambridge et al., 2014). Cameras, sensors and surveillance systems in general are potential facilitators of this effect. The sheer density and proximity of sensors and cameras, resulting from the compresence of human and machines in relatively confined spaces, may lead to an undesirable increase in these effects that are already promoted to a conventionally accepted extent by CCTV systems that are widespread in shops as theft-preventing measures.

*Third*, the capacity to collect, in principle, a substantially increased amount of behavioral and emotional data from customers, may be seen as an invite to further profiling and microtargeting aimed at increasing consumption. While this is an activity that has been embraced by internet tech giants, there are both moral objections and regulatory trends that may be worth considering while thinking of robotizing retail environments.

### *6.2. Challenging the data society*

Broadening up the perspective, the use of data in retail robot systems also provides an opportunity to further our reflection on the growing pervasiveness of data collection in our society, the power concentration that it contributes to perpetuate, and its desirability. If on the one hand the ubiquitous collection of data has been regarded as an important element towards social movement and resistance, enabling citizens to take matters into their own hands (e.g. when Trump threatened to erase federal evidence about global warming (Vera et al., 2018)), on the other hand this process is oftentimes exploited by governments (Morozov, 2012) or corporations (Zuboff, 2019) for the purposes of political and economic control. It is important to understand that most processes of data extraction occur in the context of asymmetrical power relations (Cieslik & Margócsy, 2022). This is arguably the case in the context of retail robotics, where there is likely an epistemic asymmetry between the consumer and the provider. The former has in fact rarely the competence to challenge data collection practices on ethical or legal basis, practices that are additionally justified by the pretense, common in the digital domain, of “providing a service”. Zooming out, this is another brick in the wall of a technological progress that play straight in the hands of those who are interested in perpetrating a certain status quo. This general process is vividly described by Barbrook’s last century’s history of technology design (Barbrook, 2015). Purportedly, innovation has been implicitly advocating and justifying certain ideological narratives. Expectedly, those have been functional to a certain political elite. They promoted a relentless and self-propelling neo-liberal American dream, one that’s headed at full speed towards just more technological growth. Together with space conquest, general artificial intelligence and most of the techno-optimist wet dreams, retail robotics may be seen today as yet another one–an exemplary one–of those marvelous futures which, however, doesn’t *need* to be. Or at least, not the most desirable one. As an alternative perspective, early stage deployment of robotics solutions in shops could and should become a form of what Dunne & Raby (Dunne & Raby, 2013) would call critical design experimentation: an opportunity for “social dreaming”, a unique chance to create more “socially constructive imaginary futures, [to] help people participate more actively as citizen-consumers" and thereby enable them to take a stronger political stance in designing the future they really want. Their own future.

## 7. Conclusions

In this paper, we have provided an overview of the existing and incoming retail robots as well as the common values that they will likely affect. In addition to this relatively common kind of analysis within ethics of technology, we also included inquiries into the political and cultural underpinnings of the retail system. Often, these two approaches–the more refined value analysis and the larger scale political commentary–are found in separate papers and perhaps even separate journals. However, we argue that ethics of technology benefits from having both perspectives working together. The result is a somehow introductory paper and many areas need further investigation. For example, the relevant values might be carried on in Value-Sensitive Design research, wherein technical or organizational solutions can be implemented. Our comments on the ecological disconnect within retail systems might be taken up by grocers seeking to redesign their stores to foster community. There are myriad ways the findings of this paper might move out into the world and our contribution, we hope, is providing a starting point for further ethical reflection and action within the growing field of retail robots. Quite simply, this is a technology that affects almost anyone entangled in automated retail systems as they gather their food and basic goods, which is to say, a great many people.

## References:

*AI Unmanned Convenience Store in Singapore*. (2025, November 4). Pick & GO. https://pickngo.com.sg/

Auger, J. (2013). Speculative design: Crafting the speculation. *Digital Creativity*, *24*(1), 11–35. https://doi.org/10.1080/14626268.2013.767276

Barbrook, R. (2015). *Imaginary Futures: From Thinking Machines to the Global Village*. Pluto Press. https://doi.org/10.2307/j.ctt18mbdnv

BNONews. (2020, December 27). *Robot falls down escalator at shopping mall in southeast China, hitting 2 people*. https://x.com/BNONews/status/1342981128836296704?s=20

Browning, J., & LeCun, Y. (2023). Language, common sense, and the Winograd schema challenge. *Artificial Intelligence*, *325*, 104031. https://doi.org/10.1016/j.artint.2023.104031

Carlisle, L. (2022). *Healing Grounds: Climate, Justice, and the Deep Roots of Regenerative Farming*. Island Press.

Chatzidakis, A., Hakim, J., Litter, J., & Rottenberg, C. (2020). *The Care Manifesto: The Politics of Interdependence*. Verso.

Cieslik, K., & Margócsy, D. (2022). Datafication, Power and Control in Development: A Historical Perspective on the Perils and Longevity of Data. *Progress in Development Studies*, *22*(4), 352–373. https://doi.org/10.1177/14649934221076580

Cohen, R. (2018). How Amazon’s delivery logistics redefined retail supply chains. *Journal of Supply Chain Management, Logistics and Procurement*, *1*(1), 75–86.

Costanza-Chock, S. (2020). *Design Justice: Community-Led Practices to Build the Worlds We Need*. The MIT Press. https://doi.org/10.7551/mitpress/12255.001.0001

Cui, J., & Trinkle, J. (2021). Toward next-generation learned robot manipulation. *Science Robotics*, *6*(54), eabd9461. https://doi.org/10.1126/scirobotics.abd9461

Davey, J. (2022, December 7). Why are more retailers using robots? *World Economic Forum*. https://www.weforum.org/stories/2022/12/retailers-artificial-intelligence-robots/

Davis, J., & Nathan, L. P. (2015). Value Sensitive Design: Applications, Adaptations, and Critiques. In J. van den Hoven, P. E. Vermaas, & I. van de Poel (Eds.), *Handbook of Ethics, Values, and Technological Design: Sources, Theory, Values and Application Domains* (pp. 11–40). Springer Netherlands. https://doi.org/10.1007/978-94-007-6970-0_3

DiSalvo, C. (2012). *Adversarial Design*. The MIT Press. https://doi.org/10.7551/mitpress/8732.001.0001

DiSalvo, C. (2022). *Design as Democratic Inquiry: Putting Experimental Civics into Practice*. The MIT Press. https://doi.org/10.7551/mitpress/13372.001.0001

Driess, D., & Florence, P. (2023). *PaLM-E: An embodied multimodal language model*. Google, Inc. https://research.google/blog/palm-e-an-embodied-multimodal-language-model/

Dunne, A., & Raby, F. (2013). *Speculative everything: Design, fiction, and social dreaming*. The MIT Press.

Edouard, A., Sallez, Y., Fortineau, V., Lamouri, S., & Berger, A. (2022). Automated Storage and Retrieval Systems: An Attractive Solution for an Urban Warehouse’s Sustainable Development. *Sustainability*, *14*(15), 9518. https://doi.org/10.3390/su14159518

European Parliament. (2016). *Regulation (EU) 2016/679 of the European Parliament and of the Council, the European Union’s ('EU’) new General Data Protection Regulation (‘GDPR’)*. https://ec.europa.eu/info/law/law-topic/data-protection/reform/what-does-general-data-protection-regulation-gdpr-govern_en

Faunce, W. A., Hardin, E., & Jacobson, E. H. (1962). Automation and the Employee. *The ANNALS of the American Academy of Political and Social Science*, *340*(1), 60–68.

Franssen, M., Lokhorst, G.-J., & van de Poel, I. (2024). Philosophy of Technology. In E. N. Zalta & U. Nodelman (Eds.), *The Stanford Encyclopedia of Philosophy* (Fall 2024). Metaphysics Research Lab, Stanford University. https://plato.stanford.edu/archives/fall2024/entriesechnology/

Frey, C. B., & Osborne, M. A. (2017). The future of employment: How susceptible are jobs to computerisation? *Technological Forecasting and Social Change*, *114*, 254–280.

Friedman, B., & Hendry, D. G. (2019). *Value Sensitive Design: Shaping Technology with Moral Imagination*. The MIT Press. https://doi.org/10.7551/mitpress/7585.001.0001

Friedman, B., Kahn, P. H., & Borning, and A. (2007). Value Sensitive Design and Information Systems. In *Human-computer Interaction and Management Information Systems: Foundations*. Routledge.

Gallucci, N. (2020, November 23). *Marty the robot: Non-essential worker*. Mashable. https://mashable.com/feature/marty-grocery-store-stop-and-shop-robot-covid-pandemic

Garcia Ricardez, G. A., Okada, S., Koganti, N., Yasuda, A., Uriguen Eljuri, P. M., Sano, T., Yang, P.-C., El Hafi, L., Yamamoto, M., Takamatsu, J., & Ogasawara, T. (2020). Restock and straightening system for retail automation using compliant and mobile manipulation. *Advanced Robotics*, *34*(3–4), 235–249. https://doi.org/10.1080/01691864.2019.1698460

George, A. S., George, A. S. H., & Martin, A. S. G. (2023). The Environmental Impact of AI: A Case Study of Water Consumption by Chat GPT. *Partners Universal International Innovation Journal (PUIIJ)*, *01*(02). https://doi.org/10.5281/zenodo.7855594

Giebelhausen, M., Robinson, S. G., Sirianni, N. J., & Brady, M. K. (2014). Touch versus Tech: When Technology Functions as a Barrier or a Benefit to Service Encounters. *Journal of Marketing*, *78*(4), 113–124. https://doi.org/10.1509/jm.13.0056

Gualtieri, L., Rauch, E., & Vidoni, R. (2021). Emerging research fields in safety and ergonomics in industrial collaborative robotics: A systematic literature review. *Robotics and Computer-Integrated Manufacturing*, *67*. https://doi.org/10.1016/j.rcim.2020.101998

Guendelsberger, E. (2019). *On the Clock: What Low-wage Work Did to Me and how it Drives America Insane*. Little, Brown.

Guo, E. (2022, December 19). A Roomba recorded a woman on the toilet. How did screenshots end up on Facebook? *MIT Technology Review*. https://www.technologyreview.com/2022/12/19/1065306/roomba-irobot-robot-vacuums-artificial-intelligence-training-data-privacy/

Haiven, M., & Stoneman, S. (2009). *Wal-Mart: The Panopticon of Time* (Globalization Working Papers 09/1). Institute on Globalization and the Human Condition, McMaster University.

Hartmann, F., Baumgartner, M., & Kaltenbrunner, M. (2021). Becoming Sustainable, The New Frontier in Soft Robotics. *Advanced Materials*, *33*(19). https://doi.org/10.1002/adma.202004413

Jones, E. (2023, July 17). *Explainer: What is a foundation model?* Ada Lovelace Institute. https://www.adalovelaceinstitute.org/resource/foundation-models-explainer/

Kellogg, K. C., Valentine, M. A., & Christin, A. (2020). Algorithms at Work: The New Contested Terrain of Control. *Academy of Management Annals*, *14*(1), 366–410. https://doi.org/10.5465/annals.2018.0174

Lima, Y., Barbosa, C. E., dos Santos, H. S., & de Souza, J. M. (2021). Understanding Technological Unemployment: A Review of Causes, Consequences, and Solutions. *Societies*, *11*(2). https://doi.org/10.3390/soc11020050

Makarius, E. E., Mukherjee, D., Fox, J. D., & Fox, A. K. (2020). Rising with the machines: A sociotechnical framework for bringing artificial intelligence into the organization. *Journal of Business Research*, *120*, 262–273. https://doi.org/10.1016/j.jbusres.2020.07.045

Mayfield, K. (2024). Grocery Stores as Third Spaces: The Meaning and Impact of a Neighborhood Grocery Store to Senior Center Clients in Atlanta, GA. *Journal of Nutrition Education and Behavior*, *56*(8, Supplement 1), S42. https://doi.org/10.1016/j.jneb.2024.05.099

McCambridge, J., Witton, J., & Elbourne, D. R. (2014). Systematic review of the Hawthorne effect: New concepts are needed to study research participation effects. *Journal of Clinical Epidemiology*, *67*(3), 267–277. https://doi.org/10.1016/j.jclinepi.2013.08.015

Meyer, P., Jonas, J. M., & Roth, A. (2020). Frontline Employees’ Acceptance of and Resistance to Service Robots in Stationary Retail—An Exploratory Interview Study. *Journal of Service Management Research*, *4*(1), 21–34. https://doi.org/10.15358/2511-8676-2020-1-21

Mittelstadt, B. D., Allo, P., Taddeo, M., Wachter, S., & Floridi, L. (2016). The ethics of algorithms: Mapping the debate. *Big Data & Society*, *3*(2), 1–21. https://doi.org/10.1177/2053951716679679

Morozov, E. (2012). *The Net Delusion: The Dark Side of Internet Freedom.*

Mulholland, B. J., Panesar, P. S., & Johnson, P. H. (2024). The adoption of robotics in pack houses for fresh produce handling. *The Journal of Horticultural Science and Biotechnology*, *99*(1), 9–19. https://doi.org/10.1080/14620316.2023.2247835

Murray, D., Fussey, P., Hove, K., Wakabi, W., Kimumwe, P., Saki, O., & Stevens, A. (2023). The Chilling Effects of Surveillance and Human Rights: Insights from Qualitative Research in Uganda and Zimbabwe. *Journal of Human Rights Practice*, huad020. https://doi.org/10.1093/jhuman/huad020

Mytton, D. (2021). Data centre water consumption. *Npj Clean Water*, *4*(1), 11. https://doi.org/10.1038/s41545-021-00101-w

Parsons, M. A., Mason, K. A., Wurtz, H. M., & Willen, S. S. (2024). “I want the world back”: Pandemic loneliness, bodies, and places. *Ethos*, *52*(2), 274–291. https://doi.org/10.1111/etho.12423

Pierce, J. (2021). In Tension with Progression: Grasping the Frictional Tendencies of Speculative, Critical, and other Alternative Designs. *Proceedings of the 2021 CHI Conference on Human Factors in Computing Systems*, 1–19. https://doi.org/10.1145/3411764.3445406

Rancati, G., & Maggioni, I. (2023). Neurophysiological responses to robot–human interactions in retail stores. *Journal of Services Marketing*, *37*(3), 261–275. https://doi.org/10.1108/JSM-04-2021-0126

Regulation (EU) 2024/1689 of the European Parliament and of the Council of 13 (Artificial Intelligence Act) (2024). http://data.europa.eu/eli/reg/2024/1689/oj/eng

Roethlisberger, F. J., & Dickson, W. J. (2003). *Management and the Worker* (Vol. 5). Psychology press.

Santoni de Sio, F. (2024). *Human Freedom in the Age of AI*. Routledge. https://doi.org/10.4324/9781003303244

Scharff, R. C., & Dusek, V. (2014). *Philosophy of Technology: The Technological Condition: An Anthology* (2nd edition). Wiley-Blackwell.

Shiva, V. (2016). *Who Really Feeds the World?: The Failures of Agribusiness and the Promise of Agroecology*. North Atlantic Books.

Song, C. S., & Kim, Y. K. (2022). The role of the human-robot interaction in consumers’ acceptance of humanoid retail service robots. *Journal of Business Research*, *146*, 489–503. https://doi.org/10.1016/j.jbusres.2022.03.087

Taylor, F. W. (1911). *The principles of scientific management*. Harper & Brothers.

*THE 17 GOALS | Sustainable Development*. (n.d.). Retrieved April 11, 2025, from https://sdgs.un.org/goals

Trevilla-Espinal, D., & Peña-Azcona, I. (2020). Care ethics in agroecology research: Practices from southern Mexico. *Farming Matters*, *01*, 24–27.

Turkle, S. (2011). *Alone together: Why we expect more from technology and less from each other* (pp. xvii, 360). Basic Books.

Van den Hoven, J. (2013). Value Sensitive Design and Responsible Innovation. In R. Owen, J. Bessant, & M. Heintz (Eds.), *Responsible Innovation* (pp. 75–83). John Wiley & Sons, Ltd. https://doi.org/10.1002/9781118551424.ch4

Van Den Hoven, J., Vermaas, P. E., & Van De Poel, I. (Eds.). (2015). *Handbook of Ethics, Values, and Technological Design: Sources, Theory, Values and Application Domains*. Springer Netherlands. https://doi.org/10.1007/978-94-007-6970-0

Van Doorn, J., Mende, M., Noble, S. M., Hulland, J., Ostrom, A. L., Grewal, D., & Petersen, J. A. (2016). Domo Arigato Mr. Roboto: Emergence of Automated Social Presence in Organizational Frontlines and Customers’ Service Experiences. *Journal of Service Research*, *20*(1), 43–58. https://doi.org/10.1177/1094670516679272

Van Wynsberghe, A. (2021). Sustainable AI: AI for sustainability and the sustainability of AI. *AI and Ethics*, *1*(3), 213–218. https://doi.org/10.1007/s43681-021-00043-6

Vera, L. A., Dillon, L., Wylie, S., Ohayon, J. L., Lemelin, A., Brown, P., Sellers, C., Walker, D., & the Environmental Data and Governance Initiative. (2018). DATA RESISTANCE: A SOCIAL MOVEMENT ORGANIZATIONAL AUTOETHNOGRAPHY OF THE ENVIRONMENTAL DATA AND GOVERNANCE INITIATIVE*. *Mobilization: An International Quarterly*, *23*(4), 511–529. https://doi.org/10.17813/1086-671X-24-4-511

Warren, S., & Brandeis, L. (1890). The Right to Privacy. *Harvard Law Review*, *4*(5), 193–220.

Wilkinson, E. (2022). Loneliness is a feminist issue. *Feminist Theory*, *23*(1), 23–38. https://doi.org/10.1177/14647001211062739

Xiao, L., & Kumar, V. (2021). Robotics for Customer Service: A Useful Complement or an Ultimate Substitute? *Journal of Service Research*, *24*(1), 9–29. https://doi.org/10.1177/1094670519878881

Yle News. (2024, January 30). *Food delivery robot crashes into car, flees scene of accident*. https://yle.fi/a/74-20072150

Zaga, C. (2024). Designing Robotic Imaginaries: Narratives and Futures. In *Designing Interactions with Robots*. Chapman and Hall/CRC.

Złotowski, J. A., Sumioka, H., Nishio, S., Glas, D. F., Bartneck, C., & Ishiguro, H. (2015). Persistence of the uncanny valley: The influence of repeated interactions and a robot’s attitude on its perception. *Frontiers in Psychology*, *6*. https://doi.org/10.3389/fpsyg.2015.00883

Zuboff, S. (2019). *The Age of Surveillance Capitalism: The Fight for a Human Future at the New Frontier of Power*. Profile Books. https://books.google.nl/books?id=bYL9xAEACAAJ